\documentclass[letterpaper, 10 pt, conference]{ieeeconf}  

\IEEEoverridecommandlockouts                              
\usepackage{amsmath} 
\usepackage{amsmath,amsfonts}
\usepackage{algorithmic}
\usepackage{algorithm}
\usepackage{array}
\usepackage{textcomp}
\usepackage{stfloats}
\usepackage{url}
\usepackage{verbatim}
\usepackage{graphicx}
\usepackage{cite}
\usepackage{caption}
\usepackage{multirow}
\usepackage{colortbl} 
\usepackage{xcolor}
\usepackage{subcaption}
\usepackage{arydshln}
\usepackage{placeins}
\usepackage{tabularray}
\UseTblrLibrary{booktabs}
\usepackage{caption}
\usepackage{hyperref}
\title{\LARGE \bf
Learning Virtual Passive Dynamic Walking Using the Kneed Walker Model for Guiding Policies
}

\author{Cong-Thanh Vu, Chi-Cheng Lai and Yen-Chen Liu
\thanks{This work was supported in part by the Higher Education Sprout Project, Ministry of Education, to the Headquarters of University Advancement at National Cheng Kung University (NCKU), and by the National Science and Technology Council (NSTC), Taiwan, under Grant NSTC 114-2628-E-006-010.}
\thanks{All authors are with the Department of Mechanical Engineering, National Cheng Kung University (NCKU), Tainan 70101, Taiwan. Email: {\href{mailto:vuthanh.cdt@gmail.com}{\texttt{vuthanh.cdt@gmail.com}}, \href{mailto:leo103553268@gmail.com}{\texttt{leo103553268@gmail.com}}, \href{mailto:yliu@mail.ncku.edu.tw}{\texttt{yliu@mail.ncku.edu.tw.}}}}
}

\begin{document}

\maketitle
\thispagestyle{empty}
\pagestyle{empty}

\begin{abstract}
Bipedal walking is a fundamental mode of locomotion in nature and has long inspired the development of humanoid robots. Passive dynamic walking stands out among bipedal locomotion strategies for its energy efficiency and human-like gait, but suffers from low stability and sensitivity to terrain. In this paper, we propose a novel method for realizing passive walking on a physical robot by combining a kneed walker model, a variant of passive dynamic walking, with reinforcement learning. Specifically, we develop a hierarchical control framework in which high-level behaviors are planned using a simplified passive walking model, while low-level control is handled by a reinforcement learning policy trained to bridge the gap between the idealized model and real-world dynamics. The method is validated in a Sim2Sim using two different robot platforms in the MuJoCo simulation environment. The proposed approach is compared to other approaches, demonstrating that it significantly reduces energy consumption—by approximately 16\% and 31\% in cost of transport (CoT) for two types of robots. Additionally, it generates more natural and stable motions, as shown by lower ground reaction forces.
\end{abstract}

\section{Introduction}
Bipedal walking is a fundamental form of locomotion in the biological world and has long inspired the development of legged robots. Among various strategies, passive dynamic walking has attracted significant attention due to its remarkable energy efficiency and its ability to replicate human-like gait patterns. McGeer et al. \cite{mcgeer1990passive} demonstrated that simple mechanical leg structures can achieve stable downhill walking powered solely by gravity, without the need for actuators or control systems. In these systems, gravitational potential energy compensates for energy losses due to collisions and friction, enabling sustained motion with minimal energy input.

Many studies have explored mechanical design and stability analysis to leverage the principles of passive dynamic walking. Researchers have investigated foot shape optimization for passive walkers \cite{4376312, 7487539}, extended models to include upper body dynamics \cite{wisse2004passive}, and utilized specialized structures such as rimless wheels \cite{8206379}. In addition, nonlinear phenomena such as gait stability, bifurcations, and chaotic behaviors have been analyzed to improve understanding and expand applicability \cite{9867274, 9341800}. While these efforts have significantly advanced passive walking systems, passive dynamic walkers remain inherently sensitive to external disturbances and terrain variability. Their gait is typically governed by limit cycles with narrow basins of attraction, and steeper slopes can lead to bifurcations or chaotic motion.
\begin{figure}[t]
    \centering
    \includegraphics[scale=0.49]{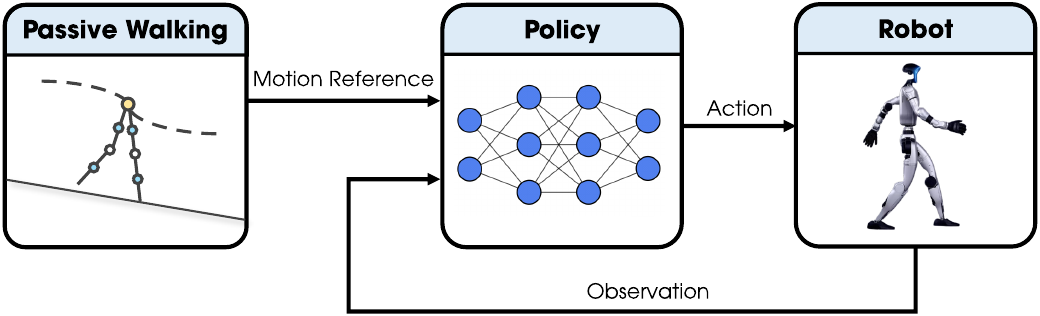}
    \caption{The proposed method incorporates reference motion generated by a passive walking model as part of the observation input and leverages it in the reward function to guide the policy in learning the advantages of passive walking.}
    \label{fig}
\end{figure}

To address these limitations, minimal actuation has been incorporated into passive systems to actively stabilize gait while maintaining energy efficiency. This semi-passive approach has demonstrated impressive capabilities, including stable long-distance walking over 65 km \cite{doi:10.1177/0278364914527485}. However, despite the addition of small amounts of energy to sustain passive walking behavior, these improvements remain largely mechanical in nature and lack sophisticated active control. Thus, their robustness and adaptability are still constrained, particularly in scenarios involving high-degree-of-freedom humanoid robots operating in dynamic environments.

Passive dynamic walking has inspired the development of various active control strategies aimed at replicating and enhancing passive gait characteristics \cite{983431,asano2004novel}. Spong et al. \cite{1463310} introduced a controlled symmetry technique combined with potential energy shaping to generate passive-like gaits on varying terrain, although their approach remained limited by narrow basins of attraction. To make the system more stable and adaptable, the authors in \cite{4264365} introduced a controller based on energy and passivity concepts. This approach helps widen the range of conditions where the system remains stable, makes stable motions more robust, and allows controlling speed on slopes. Leveraging the inverse relationship between kinetic and potential energy in passive-like systems, a kinetic energy tracking controller was developed in \cite{6224606}. Hu et al. \cite{5629445} proposed a limit cycle tracking controller using feedback linearization to guide trajectories toward the desired passive gait. Pu et al. \cite{10610661} introduced an adaptive controller for virtual passive bipedal walking on unknown uneven terrain, combining a backstepping-based trajectory tracking law with a slope estimator. Despite these advancements, most approaches remain limited to simplified robot models and encounter challenges when applied to contemporary humanoid robots operating in complex environments. 

Recently, Deep Reinforcement Learning (DRL) has emerged as a promising paradigm for robot control, enabling both single-agent and multi-agent systems to operate effectively in dynamic environments \cite{10604387}. Its ability to learn through trial and error makes DRL a highly promising approach for achieving robust and efficient legged robot locomotion. Leveraging the computational power of GPUs and large-scale parallel simulation, DRL enables training of thousands of agents simultaneously, allowing robots to learn to walk within minutes \cite{rudin2022learning}. However, the gap between simulation and the real world remains a major challenge, especially for humanoid robots \cite{doi:10.1126/scirobotics.adi9579}. While domain randomization helps improve generalization, training performance still heavily relies on the design of the reward function. However, locomotion behaviors that depend solely on reward functions often result in unnatural movements compared to humans, even if the robot can maintain balance. To address these limitations, Green et al. \cite{9380929} introduced a learning framework guided by the spring-loaded inverted pendulum (SLIP) model, which improves stability while encouraging model-conforming motion. Another study \cite{10384208} employed the Compass Walker model to generalize reward functions and reduce training time for bipedal robots. However, these approaches mainly rely on simplified models and neglect detailed knee dynamics, resulting in motions that, although consistent with the model, still lack naturalness.
\begin{figure}[t]
    \centering
    \includegraphics[scale=0.75]{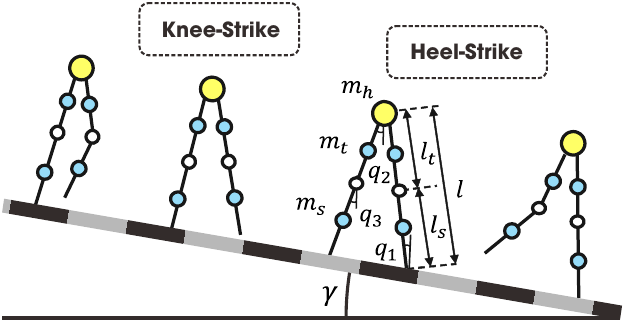} \caption{Phases of the step cycle in the kneed walker model. During each cycle, the swing leg first flexes, then extends to a knee-strike, and finally contacts the slope at heel-strike.}
    \label{fig:knee_model}
\end{figure}

In this study, we introduce an approach that utilizes DRL with the kneed walker model to train control policies aimed at achieving a passive walking style. By leveraging the natural motion patterns of bipedal locomotion, our approach uses DRL to address the instability and terrain sensitivity of passive walking through the learning of complex, nonlinear control policies. Specifically, we construct a passive walking model that uses input data representing various walking speeds as observations. Combined with designed reward functions, this setup enables the system to learn stable and adaptive passive gaits. The key contributions of this work include:
\begin{itemize}
\item To the best of our knowledge, this is the first study that employs the kneed walker model to guide a policy in learning the advantages of passive walking.
\item The proposed method is transferred in a Sim2Sim setting, demonstrating that the policy generalizes well without overfitting. The resulting motions closely resemble the reference trajectories, indicating that the policy effectively captures passive walking behavior.
\item Compared to a baseline method, the proposed approach shows superior stability and efficiency on both Unitree G1 and H1 robots. By leveraging the benefits of passive walking, it reduces the cost of transport (CoT) by 16\% and 31\% for G1 and H1, respectively. Moreover, it achieves lower ground reaction forces, further highlighting its enhanced stability during locomotion.
\end{itemize}
The paper is organized as follows. Section \ref{sec:Model} describes the kneed walker model. Section \ref{sec:Methodology} details the proposed methodology. Simulation results are presented in Section \ref{sec:Results}, and conclusions are given in Section \ref{sec:Conclusion}.
\section{Passive Dynamic Walking Model}\label{sec:Model}
This section introduces the passive walking model derived from the kneed walker model, which serves as the input for generating the reference motion used in DRL.
\subsection{Kneed Walker Model}
Modern humanoid robots are equipped with multiple degrees of freedom, enabling more accurate replication of human gait compared to simplified locomotion models. Despite this complexity, their locomotion dynamics remain predominantly governed by the dominant motions at the hip and knee joints. This research examines a passive walking model incorporating a kneed walker model \cite{chen2007passive}, which operates through two distinct continuous phases: the unlocked knee phase and the locked knee phase. During the unlocked phase, the system configuration is characterized by three generalized coordinates: stance-leg angle $q_1$, swing-leg angle $q_2$, and swing-knee angle $q_3$, constituting a three degree-of-freedom system as shown in Fig. \ref{fig:knee_model}. The motion of the robot can be described by using the Lagrange method:
\begin{align}
\textbf{M}(\textbf{q}) \ddot{\textbf{q}} +\textbf{C}(\textbf{q}, \dot{\textbf{q}}) \dot{\textbf{q}} + \textbf{G}(\textbf{q}) = 0,
\end{align}
where $\textbf{q}=[q_1,q_2,q_3]^T \in \mathbb{{R}}^{3}$ is the generalized state consisting of joint angle, and \( \textbf{M}(\textbf{q}) \in \mathbb{R}^{3 \times 3} \) is the inertia matrix, \(\textbf{C}(\textbf{q}, \dot{\textbf{q}}) \in \mathbb{R}^{3 \times 3}\) contains Coriolis and centrifugal terms, and \(\textbf{G}(\textbf{q}) \in \mathbb{R}^3 \) represents the gravitational contributions. Upon the swing knee reaching full extension and locking, the system transitions to a double-link pendulum configuration analogous to the compass gait model but with a different mass distribution. Therefore, the system's dimensionality reduces to two generalized coordinates $\textbf{q}=[q_1,q_2]^T\in \mathbb{{R}}^{2}$ with correspondingly simplified dynamics matrices \( \textbf{M}(\textbf{q}) \in \mathbb{R}^{2 \times 2} \), \( \textbf{C}(\textbf{q}, \dot{\textbf{q}}) \in \mathbb{R}^{2 \times 2} \), and \( \textbf{G}(\textbf{q}) \in \mathbb{R}^2 \). This configuration persists throughout the remainder of the swing phase until the subsequent heel-strike event initiates a new step cycle.
\subsection{Discrete Impact Dynamics}
The walking dynamics involve two critical discrete collision events: knee-strike and heel-strike, that introduce discontinuities in the system’s evolution. These instantaneous collisions cause abrupt changes in velocity, which are computed using angular momentum conservation principles at the respective joints. The model assumes infinite friction at all contact points, ensuring that the configuration remains unchanged during these discontinuous transitions while the velocities undergo instantaneous transformations.

\textbf{Knee-Strike:} The knee-strike is a discrete collision event in the three-link system that initiates the transition to the compass gait model. Since external forces act solely at the stance foot, angular momentum conservation applies to the entire system about the stance foot and to the swing leg about the hip. However, the knee-strike introduces an external impulse at the knee joint, which prevents angular momentum conservation at that joint. By applying the relevant conservation equations, we obtain the velocities after collision for both the stance and swing leg joint angles. After the collision, the knee joint angle $q_3$ will align with (or follows) the angle $q_2$, with its velocity constrained to match that of the second link. The velocity transformation is expressed as:
\begin{align}
\textbf{Q}^+ \begin{bmatrix} \dot{q}_1 \\ \dot{q}_2 \end{bmatrix}^+ &=\textbf{Q}^-\begin{bmatrix} \dot{q}_1 \\ \dot{q}_2 \\ \dot{q}_3 \end{bmatrix}^-
,\quad \dot{q}_3^+ = \dot{q}_2^+.
\end{align}
Here, $\textbf{Q}^-$ and $\textbf{Q}^+$ are the velocity transformation matrices before and after the collision, where $\textbf{Q}^- \in \mathbb{R}^{2 \times 3}$ and $\textbf{Q}^+ \in \mathbb{R}^{2 \times 2}$.

\textbf{Heel-Strike:} At the instant of heel-strike, external forces act exclusively at the point of contact, producing no torque about that location. As a result, no external torques influence the system, ensuring conservation of angular momentum with respect to the impacting foot. Moreover, angular momentum of the swing leg about the hip joint is also preserved immediately after impact. Following the collision, the model updates by swapping the roles of the legs, the foot that made contact becomes the new stance foot. The system then proceeds with the unconstrained three-link dynamics to begin the next step, with the knee joint’s angle and angular velocity reset to match those of the second joint. The transformation corresponding to heel-strike is mathematically described as follows:
\begin{align}
\textbf{Q}^{+} \begin{bmatrix} \dot{q}_1 \\ \dot{q}_2 \end{bmatrix}^+= \textbf{Q}^{-} \begin{bmatrix} \dot{q}_1 \\ \dot{q}_2 \end{bmatrix}^-,
\quad \dot{q}_3^{+} = \dot{q}_2^{+}.
\end{align}

The transition between the stance and swing legs occurs instantaneously during these impact events, allowing the robot to advance to the next step.

\subsection{Passive Walking Trajectory}
After constructing the passive walking model, a dataset of passive locomotion trajectories was generated for the two experimental robots, Unitree G1 and Unitree H1. The trajectories were obtained by simulating the kneed walker model on a sloped surface with an appropriate incline, allowing it to walk stably under gravity without any active actuation. The resulting motion patterns were recorded over multiple gait cycles and stored as reference trajectories. 

The models for both robots simplify each leg segment's mass to a point mass, neglecting the inertial effects along the links. This includes the hip mass ($m_h$), thigh mass ($m_t$), and shank mass ($m_s$), as well as the lengths of the thigh ($l_t$), shank ($l_s$), and the total leg length ($l$), as illustrated in Fig.~\ref{fig:knee_model}. The specific numerical values of these parameters are derived from the actual physical specifications of the Unitree G1 and H1 robots and are listed in Table~\ref{tab:table1}. 
\begin{table}[t]
    \caption{Parameters of kneed walker model based on Unitree G1 and H1.}
    \centering
    \label{tab:table1}
    \begin{tabular}{cccl}
    \toprule
    \midrule
    \textbf{Parameter} & \textbf{Unitree G1} & \textbf{Unitree H1} & \textbf{Description} \\
   \midrule
    $m_h$   & 20.63 kg  & 43.15 kg     & mass of the hip   \\
    $m_t$   & 4.57 kg   & 6.38 kg      & mass of the thigh \\
    $m_s$   & 2.61 kg   & 2.17 kg      & mass of the shank \\
    $l_t$   & 0.25 m    & 0.49 m       & thigh length \\
    $l_s$   & 0.35 m    & 0.46 m       & shank length \\
         \midrule
        \bottomrule
    \end{tabular}
\end{table}

The collected dataset comprises two types of trajectories: (i) task-space trajectories, including the center of mass (CoM) position $\mathbf{\hat{p}}_{c}$ and the end-effector (point-foot) position $\hat{\mathbf{p}}_{ee}$ relative to the base position; and (ii) joint-space trajectories, consisting of hip and knee joint angles $\hat{\mathbf{q}}$ and their angular velocities $\dot{\hat{\mathbf{q}}}$.
\section{Learning Passive Locomotion}\label{sec:Methodology}
In this section, we propose a DRL framework that enables the control policy to learn the characteristic motion patterns of passive dynamic walking, such as energy efficiency. Additionally, the policy is designed to overcome the inherent limitations of passive dynamic walking, including instability, high sensitivity to terrain variations, and incompatibility with modern robots that possess a high number of degrees of freedom.
\subsection{Observation and Action Space}
The observation is comprised of the robot state information, including base linear velocity $\mathbf{v}_{\text{base}} $, base angular velocity $\boldsymbol{\omega}_{\text{base}}$, projected gravity $\mathbf{g}_{\text{proj}}$ (reflecting the robot’s orientation), velocity commands $\textbf{v}_{\text{cmd}}$, joint position and velocities $\mathbf{q}\ ,\dot{\mathbf{q}}$, and previous control actions $\mathbf{a}_{\text{prev}}$. Formally, the observation vector at time step $t$ is defined as:
\begin{align*}
\mathbf{o}_{t} = \left[\mathbf{v}_{\text{base}},\ \boldsymbol{\omega}_{\text{base}},\ \mathbf{g}_{\text{proj}},\ \textbf{v}_{\text{cmd}},\ \mathbf{q},\ \dot{\mathbf{q}},\ \mathbf{a}_{\text{prev}}\right] .
\end{align*}

In addition, inspired by passive dynamic walking principles, a supplementary observation vector provides reference trajectories generated by the proposed passive dynamic walking model:
\begin{align*}
\mathbf{o}_{p,t}= \left[\hat{\mathbf{p}}_{c},\ \hat{\mathbf{p}}_{ee},\ \hat{\mathbf{q}},\ \dot{\hat{\mathbf{q}}}\right]\ .
\end{align*}
This observation serves as a guide, encouraging the robot to achieve more natural and efficient locomotion.

The policy outputs target joint positions for all actuated joints at a frequency of 50~Hz. These targets are subsequently processed by low-level PD controllers running at 1~kHz, which perform closed-loop position control to translate the high-level commands into precise joint actuation.
\subsection{Reward Function}
\begin{figure*}
    \centering
    \includegraphics[scale=1.3]{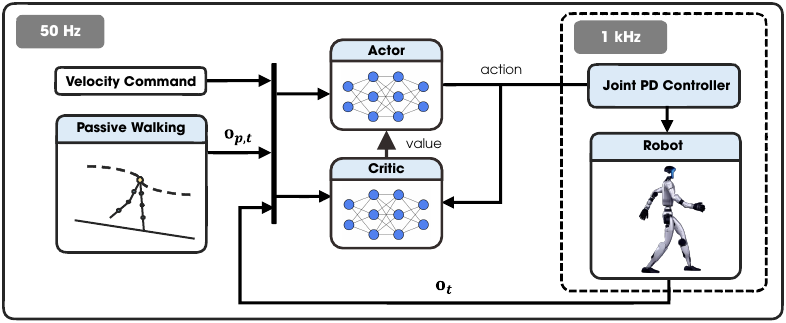}
    \caption{Overall structure of the proposed framework: Two observations are utilized at time step $t$—the reference trajectory from the passive walking model $\mathbf{o}_{p,t}$ and the current robot state $\mathbf{o}_t$. The policy operates at 50 Hz and outputs actions as target joint positions to a low-level joint PD controller running at 1 kHz.}
    \label{fig:framework}
\end{figure*}
The reward function is composed of two primary components: the passive learning reward and the task reward. The passive learning reward measures how accurately the robot follows the target trajectory defined by key state variables derived from the passive dynamics model. These variables include the CoM trajectory \(\mathbf{\hat{p}}_{\mathbf{c}}\), the end-effector positions \(\mathbf{\hat{p}}_{\mathrm{ee}}\) corresponding to the robot’s foot link positions, as well as the hip pitch and knee joint angles and their angular velocities \(\mathbf{\hat{q}}\) and \(\dot{\hat{\mathbf{q}}}\). Each of these elements is weighted appropriately to ensure close alignment of the robot’s motion with the reference passive trajectory, thereby enhancing stability.

The task reward component is designed to achieve the desired behavior, specifically to track the user’s input velocity command \(\mathbf{v}_{\text{cmd}}\). By integrating these two rewards, the robot is encouraged both to follow the passive walking dynamics and to respond effectively to user velocity commands. The reward functions can be described as:
\begin{align}
\mathbf{r} &= \mathbf{r}_{\text{passive}} + \mathbf{r}_{\text{task}} \notag \\
  &= 
  \underbrace{
    w_{\text{CoM}} r_{\text{CoM}} + 
    w_{\text{ee}} r_{\text{ee}} + 
    w_{\boldsymbol{q}} r_{\boldsymbol{q}} + 
    w_{\dot{\boldsymbol{q}}} r_{\dot{\boldsymbol{q}}}
  }_{\text{passive learning reward}} +
  \underbrace{
    w_{\text{vel}} r_{\text{vel}}
  }_{\text{task reward}}.
\end{align}
Table \ref{tab:table2} provides detailed definitions and the assigned weight values for each component of the reward function.
\begin{table}[h]
    \centering
    \caption{Reward terms configuration.}
    \label{tab:table2}
    \begin{tabular}{ccc}
    \toprule
    \midrule
    \textbf{Reward Component} & \textbf{Description} & \textbf{Weight} \\
    \midrule
    $r_{CoM}$   &  $exp({-||\textbf{p}_c-\hat{\textbf{p}}_c||})$ & 0.5 \\
    $r_{ee}$  &  $exp({-||\textbf{p}_{ee}-\hat{\textbf{p}}_{ee}||}) $ &0.5 \\
    $r_{\textbf{q}}$     &  $exp({-||\textbf{q}-\hat{\textbf{q}}||})$ &0.4  \\
    $r_{\dot{\textbf{q}}}$    &  $exp({-||\dot{\textbf{q}}-\dot{\hat{\textbf{q}}}||})$ &0.2 \\
    $r_{vel}$        &  $exp({-||\textbf{v}_{base} - \textbf{v}_{cmd}||})$ &0.5\\
    \midrule
    \bottomrule
    \end{tabular}
\end{table}
\subsection{Network Architecture}
The proposed DRL framework is based on Proximal Policy Optimization (PPO) \cite{schulman2017proximal}. The implementation adopts an actor-critic architecture, in which both the actor and critic share a fully connected feedforward neural network comprising three hidden layers with sizes [512, 256, 128]. Each layer employs the Exponential Linear Unit (ELU) activation function to promote training stability and facilitate faster convergence. During training, an appropriate passive trajectory is selected based on the current velocity command, serving as a reference to guide the robot’s motion. This trajectory is embedded within the observation space and leveraged by the policy to inform its action decisions. The Markov Decision Process (MDP) formulation includes termination conditions that are triggered either when the robot falls or when the maximum number of simulation steps is reached. Additionally, domain randomization techniques are employed to enhance the policy’s generalization capability across varying environmental conditions, thereby reducing the risk of overfitting to the training environment. The overall diagram of the proposed method is shown in Fig.~\ref{fig:framework}.
\section{Results and Discussion}\label{sec:Results}
In this section, we train and deploy the proposed method on two different robots: Unitree G1 and Unitree H1. The trained policy is then compared with existing baseline methods across three different locomotion speeds.
\subsection{Simulation Setup}
The proposed method is trained within the MJX environment \cite{mujoco_playground_2025} with parallel training support enabled by CUDA, which significantly accelerates the training process. Two robots, Unitree G1 and H1, are trained simultaneously using 8912 agents on a workstation equipped with an Intel Xeon W5-3435X CPU and an RTX A6000 GPU. The training process for both robots takes approximately 30 minutes. Upon completion of training, we conduct Sim2Sim experiments to validate the performance of the proposed method within the MuJoCo simulation environment. Subsequently, the method is deployed and compared against previous studies across three different locomotion speeds: 0.5 m/s, 1.0 m/s, and 1.5 m/s.
\subsection{Simulation Results}
\begin{figure*}[t]
\centering
\includegraphics[scale=0.38,page=1]{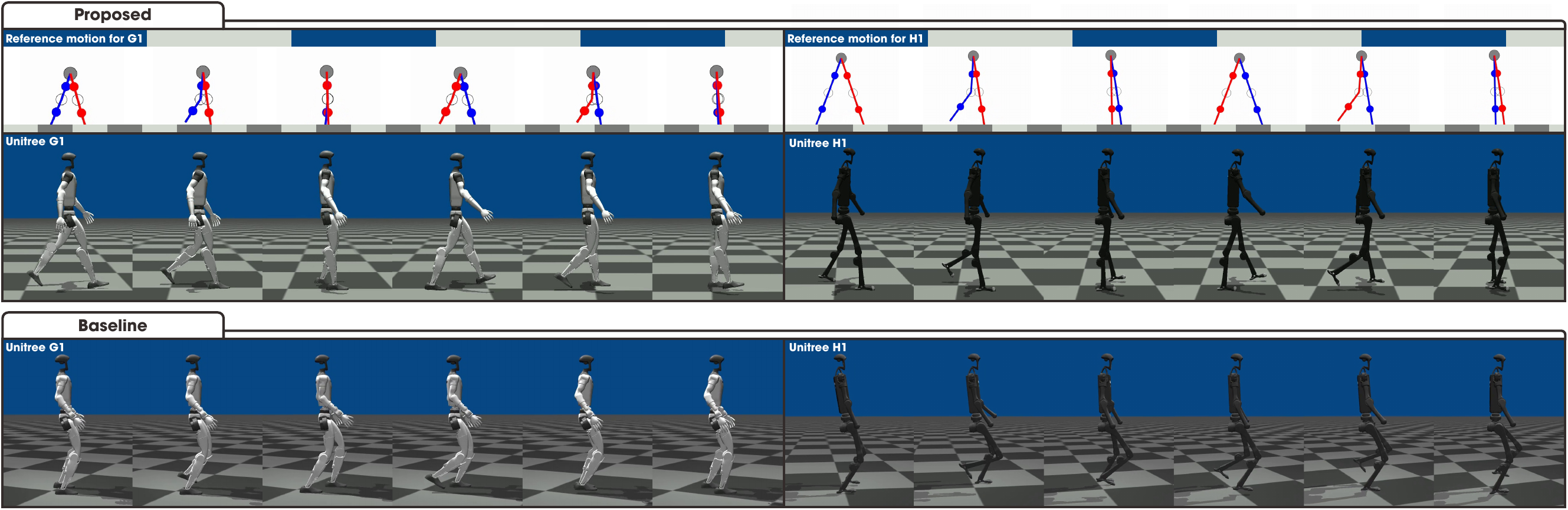}
\caption{Comparison of motions between passive dynamic walking, the learned passive-style model, and the baseline. The top row illustrates the desired passive dynamic walking motion to be learned, followed by motions reproduced by the learned policy for the Unitree G1 and Unitree H1 robots. The bottom row shows the motions generated by the baseline method.}
\label{fig:motion}
\end{figure*}
\begin{table}[t]
    \centering
    \caption{Comparison CoT between the proposed and baseline on Unitree G1 and H1 at different speeds.}
    \begin{tabular}{lcccc}
        \toprule
        \midrule
        \textbf{Robot} & \textbf{Vel. (m/s)} & \textbf{Baseline} & \textbf{Proposed}   & \textbf{Improvement (\%)}\\
         \midrule
        \multirow{3}{*}{\textbf{G1}} 
            & 0.5 & 14.7 & 12.1 & 17.68 \\
            & 1.0 & 9.3 & 7.8 & 16.13\\
            & 1.5 & 6.7 & 5.5 & 17.91 \\
         \midrule
        \multirow{3}{*}{\textbf{H1}} 
            & 0.5 & 20.25 & 14.2 &29.87\\
            & 1.0 & 14.25 & 9.18 &35.58 \\
            & 1.5 & 9.5 & 6.5 &31.58\\
        \midrule
        \bottomrule
    \end{tabular}
    \label{tab:compare}
\end{table}
To validate the performance of the proposed method, we compare it with the approach presented in \cite{10802680}, which uses baseline reward functions commonly applied for humanoid reinforcement learning tasks in MuJoCo and Isaac Sim environments. The comparison is conducted across three different speed ranges using the same policy, based on the following metrics:
\begin{itemize}
    \item Energy consumption: We compare CoT between the proposed method and the baseline, which allows for evaluating the energy efficiency of different robots or controllers.
    \item Gait patterns: The locomotion is assessed through motion analysis to ensure that the robot’s movements appear natural and biomechanically plausible.
     \item Ground reaction forces: The forces exerted on the ground are analyzed to evaluate the robot’s stepping dynamics and overall stability during locomotion.
\end{itemize}

Energy consumption is evaluated through the cost of transport (CoT), measured over a duration of 10 seconds, and defined as
\begin{equation}
\mathrm{CoT} = \frac{\sum_{\text{actuators}} [\tau \dot{\theta}]}{w \cdot \| v \|},
\end{equation}
where $\tau$ is the joint torque, $\dot{\theta}$ is the joint velocity, $w$ is the robot’s weight, and $\|v\|$ is the velocity.

The comparison between the proposed method and the baseline is presented in Table \ref{tab:compare}. It can be observed that across all tested speeds, the proposed method achieves significant energy savings by learning locomotion patterns inspired by passive walking. pecifically, the Unitree G1 demonstrates an energy reduction of approximately 16\%, while the Unitree H1 achieves greater savings of 29\% to 35\% across the three evaluated speeds. Notably, while the proposed method exhibits arm-swinging motion and the baseline maintains nearly fixed arm movements (Fig. \ref{fig:motion}), the proposed still achieves lower energy consumption. These results indicate that the robots have successfully learned locomotion behaviors based on passive walking principles, leading to more energy-efficient movement. Moreover, the rewards designed in the baseline primarily focus on encouraging the robot to move forward, but they lack considerations for natural and efficient gait patterns. As a result, the robot consumes more energy compared to the proposed method.

The motion generated over one gait cycle by the policy trained with the proposed method is illustrated in Fig. \ref{fig:motion}. It can be observed that the motions produced by the proposed method closely resemble the reference motion from passive dynamic walking for both tested robots. Specifically, the gait learned from passive walking exhibits a straight knee posture during both the stance and swing phases, unlike the baseline method, where the knee remains bent regardless of the phase. Moreover, the stepping pattern and inter-leg distance during transitions appear more natural in the proposed method, whereas the baseline results in much shorter and less dynamic steps.
\begin{figure}[t]
\centerline{\includegraphics[scale=0.27,page=1]{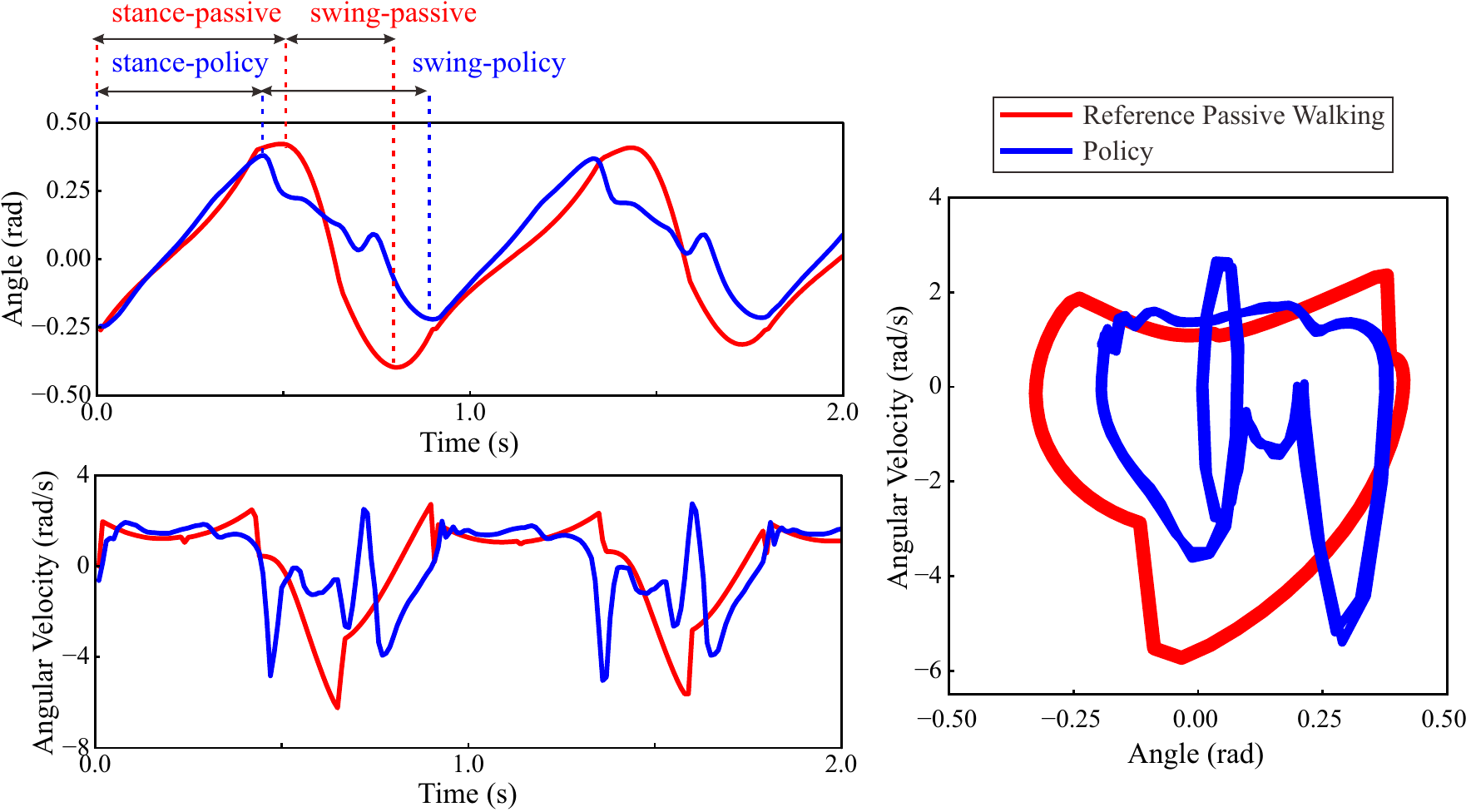}}
\caption{Joint angle, angular velocity, and phase portrait of the Hip Pitch joint of the Unitree H1 robot, comparing the learned policy with the reference passive walking motion.}
\label{fig:phase}
\end{figure}

The ability to learn motion patterns from the passive walking style is further demonstrated in Fig. \ref{fig:phase}, which illustrates the position and angular velocity of the hip joint of the Unitree H1, along with a phase portrait comparing the reference motion from passive walking and the learned policy. One noticeable difference is that the reference motion completes a swing and stance cycle in a shorter duration than the learned policy. Although the policy follows the hip position during the stance phase, significant discrepancies in both position and velocity emerge—particularly during the transition from stance to swing. This mismatch stems from the fact that passive motion models typically involve a simple robot with only four degrees of freedom at the hip and knee, whereas the actual robot features substantially more: 18 DoFs for the Unitree H1 and 23 for the Unitree G1, as well as different mechanical designs. Moreover, the learned policy's motion is influenced by arm movement, body mass distribution, and other physical dynamics inherent in the simulated environment. However, the resulting motions remain similar to those of the passive walking model.

\begin{figure}[t]
\centerline{\includegraphics[scale=0.34,page=1]{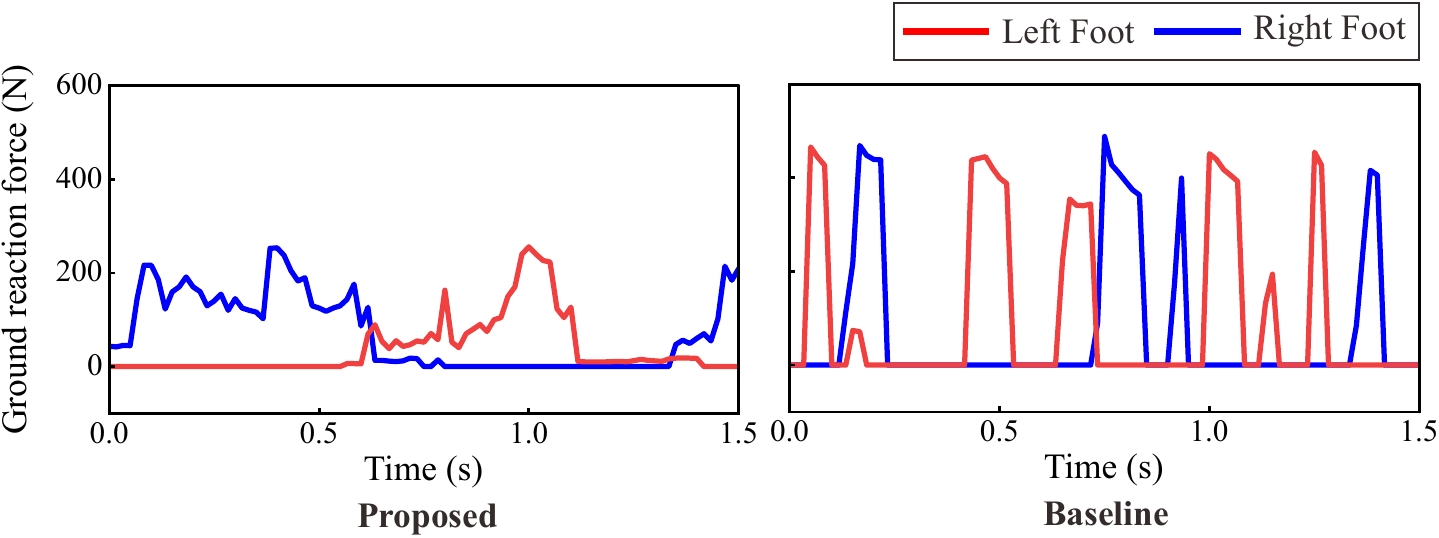}}
\caption{Ground Reaction Forces of the Unitree G1 robot from the proposed method and the baseline.}
\label{fig:contactg1}
\end{figure}
\begin{figure}[t]
\centerline{\includegraphics[scale=0.34,page=1]{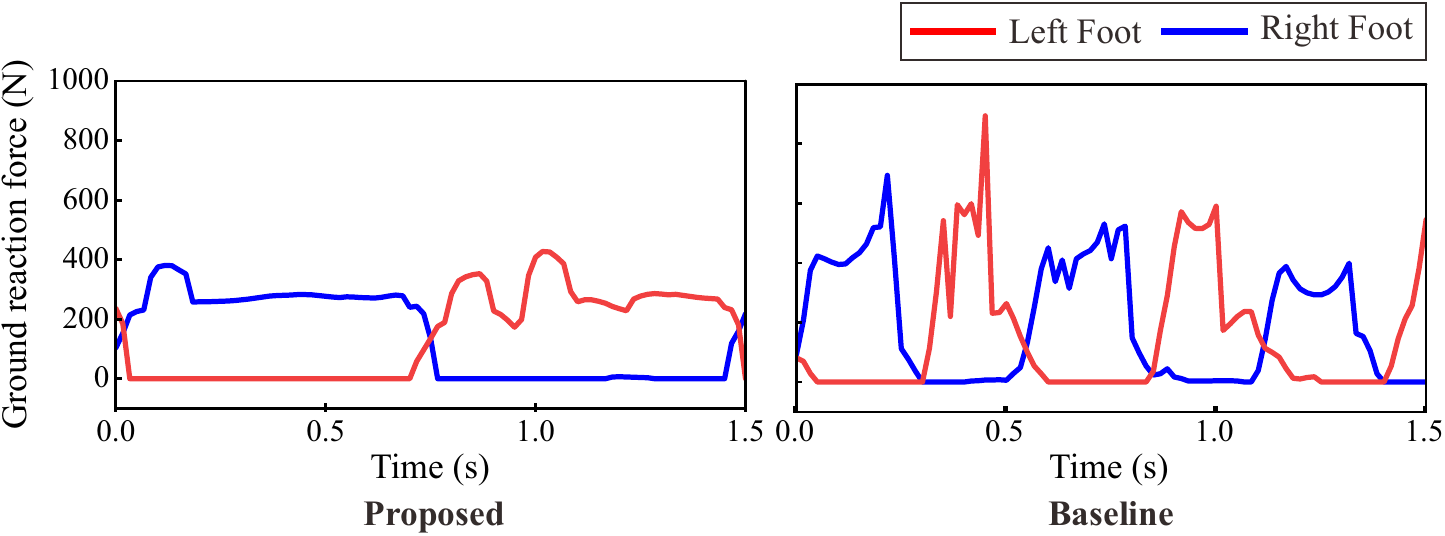}}
\caption{Ground Reaction Forces of the Unitree H1 robot from the proposed method and the baseline.}
\label{fig:contacth1}
\end{figure}

The ground reaction forces generated by the feet of the Unitree G1 and H1 robots are shown in Fig. \ref{fig:contactg1} and Fig. \ref{fig:contacth1}, respectively. It can be observed that the ground reaction forces produced by the proposed method are significantly lower compared to the baseline. This indicates smoother and more stable movements, as opposed to the hard contacts with the ground seen in the baseline, which can lead to instability. Furthermore, within the same time interval, the baseline generates more steps than the proposed method. This is evidenced by the higher frequency of ground reaction force peaks in the baseline compared to the proposed method.
\section{Conclusion}\label{sec:Conclusion}
In this study, we introduced a novel approach that enables humanoid robots with many degrees of freedom to leverage the advantages of passive dynamic walking. Our method allows the learning of natural locomotion patterns while significantly reducing energy consumption, as achieved by passive dynamic walking. It uses reference trajectories from a passive walking model to guide the policy in learning the desired motions. Results show that the trained policy successfully replicates passive dynamic walking-like movements when verified on two robot models, Unitree G1 and Unitree H1, in a simulation environment. Moreover, comparisons with a baseline reward method demonstrate that our approach produces more natural motions and achieves a significant reduction in energy consumption in terms of CoT. Additionally, it yields more stable walking, as indicated by lower ground contact forces compared to the baseline. Future work will explore testing the proposed method on sloped terrain and transferring the learned policy to real robot hardware for further validation.

\bibliographystyle{IEEEtran}
\bibliography{reference.bib}

@article{mcgeer1990passive,
  title={Passive dynamic walking},
  author={McGeer, Tad},
  journal={The international journal of robotics research},
  volume={9},
  number={2},
  pages={62--82},
  year={1990},
  publisher={Sage Publications Sage CA: Thousand Oaks, CA}
}

@article{doi:10.1177/0278364914527485,
author = {Pranav A. Bhounsule and Jason Cortell and Anoop Grewal and Bram Hendriksen and J. G. Daniël Karssen and Chandana Paul and Andy Ruina},
title ={Low-bandwidth reflex-based control for lower power walking: 65 km on a single battery charge},

journal = {The International Journal of Robotics Research},
volume = {33},
number = {10},
pages = {1305-1321},
year = {2014},
doi = {10.1177/0278364914527485},
}

@INPROCEEDINGS{7487539,
  author={Asano, Fumihiko and Saka, Toshiaki and Harata, Yuji},
  booktitle={2016 IEEE International Conference on Robotics and Automation (ICRA)}, 
  title={3-DOF passive dynamic walking of compass-like biped robot with semicircular feet generated on slippery downhill}, 
  year={2016},
  volume={},
  number={},
  pages={3570-3575},
  doi={10.1109/ICRA.2016.7487539}}

@article{wisse2004passive,
  title={Passive dynamic walking model with upper body},
  author={Wisse, Martijn and Schwab, Arend L and van der Helm, Frans CT},
  journal={Robotica},
  volume={22},
  number={6},
  pages={681--688},
  year={2004},
  publisher={Cambridge University Press}
}

@INPROCEEDINGS{8206379,
  author={Jia, Wenchuan and Yang, Jiang and Bi, Liangyu and Zhang, Quan and Sun, Yi and Pu, Huayan and Ma, Shugen},
  booktitle={2017 IEEE/RSJ International Conference on Intelligent Robots and Systems (IROS)}, 
  title={Modelling and analysis of the passive planar rimless wheel mechanism in universal domain}, 
  year={2017},
  volume={},
  number={},
  pages={4969-4975},
  doi={10.1109/IROS.2017.8206379}}

@INPROCEEDINGS{9867274,
  author={Iwatani, Yasushi and Kinugasa, Tetsuya},
  booktitle={2022 American Control Conference (ACC)}, 
  title={A necessary condition for passive dynamic walking}, 
  year={2022},
  volume={},
  number={},
  pages={1885-1890},
  doi={10.23919/ACC53348.2022.9867274}}

@INPROCEEDINGS{9341800,
  author={Okamoto, Kota and Aoi, Shinya and Obayashi, Ippei and Kokubu, Hiroshi and Senda, Kei and Tsuchiya, Kazuo},
  booktitle={2020 IEEE/RSJ International Conference on Intelligent Robots and Systems (IROS)}, 
  title={Disappearance of chaotic attractor of passive dynamic walking by stretch-bending deformation in basin of attraction}, 
  year={2020},
  volume={},
  number={},
  pages={3908-3918},
  doi={10.1109/IROS45743.2020.9341800}}

@ARTICLE{1463310,
  author={Spong, M.W. and Bullo, F.},
  journal={IEEE Transactions on Automatic Control}, 
  title={Controlled symmetries and passive walking}, 
  year={2005},
  volume={50},
  number={7},
  pages={1025-1031},
  doi={10.1109/TAC.2005.851449}}

@INPROCEEDINGS{4376312,
  author={Kim, Joohyung and Choi, Chong-Ho and Spong, Mark W.},
  booktitle={2007 IEEE International Conference on Control and Automation}, 
  title={Passive Dynamic Walking with Symmetric Fixed Flat Feet}, 
  year={2007},
  volume={},
  number={},
  pages={24-30},
  doi={10.1109/ICCA.2007.4376312}}

@ARTICLE{4264365,
  author={Spong, Mark W. and Holm, Jonathan K. and Lee, Dongjun},
  journal={IEEE Robotics \& Automation Magazine}, 
  title={Passivity-Based Control of Bipedal Locomotion}, 
  year={2007},
  volume={14},
  number={2},
  pages={30-40},
  doi={10.1109/MRA.2007.380638}}

@INPROCEEDINGS{10610661,
  author={Pu, Lishen and Liu, Yixuan and Zheng, Aiqun and Qi, Bofeng and Xu, Chunquan},
  booktitle={2024 IEEE International Conference on Robotics and Automation (ICRA)}, 
  title={Adaptive Passive Biped Dynamic Walking on Unknown Uneven Terrain}, 
  year={2024},
  volume={},
  number={},
  pages={13100-13106},
  doi={10.1109/ICRA57147.2024.10610661}}

@INPROCEEDINGS{6224606,
  author={Xu, C. and Ming, A. and Shimojo, M.},
  booktitle={2012 IEEE International Conference on Robotics and Automation}, 
  title={A unified framework for virtual passive bipedal gait generation}, 
  year={2012},
  volume={},
  number={},
  pages={3141-3146},
  doi={10.1109/ICRA.2012.6224606}}

@ARTICLE{5629445,
  author={Hu, Yong and Yan, Gangfeng and Lin, Zhiyun},
  journal={IEEE Transactions on Robotics}, 
  title={Feedback Control of Planar Biped Robot With Regulable Step Length and Walking Speed}, 
  year={2011},
  volume={27},
  number={1},
  pages={162-169},
  doi={10.1109/TRO.2010.2085471}}

@article{
doi:10.1126/scirobotics.adi9579,
author = {Ilija Radosavovic  and Tete Xiao  and Bike Zhang  and Trevor Darrell  and Jitendra Malik  and Koushil Sreenath },
title = {Real-world humanoid locomotion with reinforcement learning},
journal = {Science Robotics},
volume = {9},
number = {89},
pages = {eadi9579},
year = {2024},
doi = {10.1126/scirobotics.adi9579},
eprint = {https://www.science.org/doi/pdf/10.1126/scirobotics.adi9579}}

@ARTICLE{9380929,
  author={Green, Kevin and Godse, Yesh and Dao, Jeremy and Hatton, Ross L. and Fern, Alan and Hurst, Jonathan},
  journal={IEEE Robotics and Automation Letters}, 
  title={Learning Spring Mass Locomotion: Guiding Policies With a Reduced-Order Model}, 
  year={2021},
  volume={6},
  number={2},
  pages={3926-3932},
  doi={10.1109/LRA.2021.3066833}}

@inproceedings{rudin2022learning,
  title={Learning to walk in minutes using massively parallel deep reinforcement learning},
  author={Rudin, Nikita and Hoeller, David and Reist, Philipp and Hutter, Marco},
  booktitle={Conference on Robot Learning},
  pages={91--100},
  year={2022},
  organization={PMLR}
}

@INPROCEEDINGS{10384208,
  author={Harnack, Daniel and Lüth, Christoph and Gross, Lukas and Kumar, Shivesh and Kirchner, Frank},
  booktitle={2023 62nd IEEE Conference on Decision and Control (CDC)}, 
  title={Deriving Rewards for Reinforcement Learning from Symbolic Behaviour Descriptions of Bipedal Walking}, 
  year={2023},
  volume={},
  number={},
  pages={2135-2140},
  doi={10.1109/CDC49753.2023.10384208}}

@ARTICLE{983431,
  author={Asano, F. and Yamakita, M.},
  journal={IEEE Transactions on Systems, Man, and Cybernetics - Part A: Systems and Humans}, 
  title={Virtual gravity and coupling control for robotic gait synthesis}, 
  year={2001},
  volume={31},
  number={6},
  pages={737-745},
  doi={10.1109/3468.983431}}

@article{asano2004novel,
  title={A novel gait generation for biped walking robots based on mechanical energy constraint},
  author={Asano, Fumihiko and Yamakita, Masaki and Kamamichi, Norihiro and Luo, Zhi-Wei},
  journal={IEEE Transactions on Robotics and Automation},
  volume={20},
  number={3},
  pages={565--573},
  year={2004},
  publisher={IEEE}
}

@phdthesis{chen2007passive,
  title={Passive dynamic walking with knees: A point foot model},
  author={Chen, Hsu and others},
  year={2007},
  school={Massachusetts Institute of Technology}
}

@article{schulman2017proximal,
  title={Proximal policy optimization algorithms},
  author={Schulman, John and Wolski, Filip and Dhariwal, Prafulla and Radford, Alec and Klimov, Oleg},
  journal={arXiv preprint arXiv:1707.06347},
  year={2017}
}

@misc{mujoco_playground_2025,
  title = {MuJoCo Playground: An open-source framework for GPU-accelerated robot learning and sim-to-real transfer.},
  author = {Zakka, Kevin and Tabanpour, Baruch and Liao, Qiayuan and Haiderbhai, Mustafa and Holt, Samuel and Luo, Jing Yuan and Allshire, Arthur and Frey, Erik and Sreenath, Koushil and Kahrs, Lueder A. and Sferrazza, Carlo and Tassa, Yuval and Abbeel, Pieter},
  year = {2025},
  publisher = {GitHub},
}

@INPROCEEDINGS{10802680,
  author={Marum, Bart van and Shrestha, Aayam and Duan, Helei and Dugar, Pranay and Dao, Jeremy and Fern, Alan},
  booktitle={2024 IEEE/RSJ International Conference on Intelligent Robots and Systems (IROS)}, 
  title={Revisiting Reward Design and Evaluation for Robust Humanoid Standing and Walking}, 
  year={2024},
  volume={},
  number={},
  pages={11256-11263},
  doi={10.1109/IROS58592.2024.10802680}}

@INPROCEEDINGS{10604387,
  author={Vu, Cong-Thanh and Liu, Yen-Chen},
  booktitle={2024 13th International Workshop on Robot Motion and Control (RoMoCo)}, 
  title={Deep Reinforcement Learning for Multi-Robot Local Path Planning in Dynamic Environments}, 
  year={2024},
  volume={},
  number={},
  pages={267-272},
  doi={10.1109/RoMoCo60539.2024.10604387}}

\end{document}